\pdfoutput=1
\documentclass[letterpaper, 10 pt, conference]{ieeeconf}
\IEEEoverridecommandlockouts
\usepackage{cite}

\usepackage{amsmath}
\usepackage{amssymb}
\usepackage{graphicx}
\usepackage{booktabs}
\usepackage{array}
\usepackage{xcolor}
\usepackage[normalem]{ulem}
\usepackage{tikz}
\usepackage{url}
\usetikzlibrary{positioning, arrows.meta, calc, fit, backgrounds, decorations.pathmorphing}

\definecolor{salblue}{HTML}{2B63C4}
\definecolor{stdorange}{HTML}{E0742A}

\newcommand{\newcolor}{red}

\newtheorem{lemma}{Lemma}

\newcounter{experiment}
\newcommand{\experiment}[1]{\refstepcounter{experiment}\paragraph{Experiment \theexperiment\ (#1)}}

\newcommand{\der}[2]{D_{#1}#2}
\newcommand{\E}{\mathcal{E}}
\newcommand{\R}{\mathbb{R}}

\newcommand{\sal}{\textsc{saltation}}
\newcommand{\std}{\textsc{standard}}

\makeatletter
\def\@IEEEsectpunct{.\ \,}
\def\paragraph{\@startsection{paragraph}{4}{\parindent}{0ex plus 0.1ex minus 0.1ex}{0ex}{\normalfont\normalsize\bfseries\boldmath}}
\def\subparagraph{\@startsection{subparagraph}{5}{2\parindent}{0ex plus 0.1ex minus 0.1ex}{0ex}{\normalfont\normalsize\bfseries\boldmath}}
\makeatother

\title{\LARGE \bf Empowerment in Hybrid Dynamical Systems}

\author{Noam Smilovich$^{1}$, Daniel Polani$^{2}$ and Stas Tiomkin$^{1}$%
\thanks{$^{1}$Noam Smilovich and Stas Tiomkin are with the Department of Computer Science, Texas Tech University,
        Lubbock, TX, USA {\tt\small \{noam.smilovich, stas.tiomkin\}@ttu.edu}}%
\thanks{$^{2}$Daniel Polani is with the Department of Computer Science, University of Hertfordshire, Hatfield, UK
        {\tt\small d.polani@herts.ac.uk}}%
}

\begin{document}

\newsavebox{\teaserbox}
\makeatletter
\def\@IEEEaftertitletext{%
  \setbox\teaserbox\vbox{\hsize\textwidth\centering
    \begin{tikzpicture}[
    x=1cm, y=1cm, >=Stealth, line join=round,
    every node/.style={font=\lbl, text=inkC, inner sep=1.5pt},
    card/.style={fill=cardC, draw=cardEdgeC, line width=0.5pt, rounded corners=4pt},
    cardtitle/.style={font=\ttl, anchor=west, inner sep=0pt},
    nominal/.style={line width=1.15pt, inkC},
    upper/.style={line width=0.85pt, plusC},
    lower/.style={line width=0.85pt, minusC, dash pattern=on 3pt off 1.5pt},
    jump/.style={line width=0.55pt, dash pattern=on 0.9pt off 1.1pt, -{Stealth[length=3pt, width=2.5pt]}},
    spread/.style={fill=coneC, fill opacity=0.15, draw=none},
    ghostfill/.style={fill=coneC, fill opacity=0.07, draw=none},
    guard/.style={line width=1.0pt, guardC, line cap=round},
    guardlbl/.style={text=guardC},
    field/.style={-{Stealth[length=2.1pt, width=1.7pt]}, line width=0.45pt, fieldC},
    mismatch/.style={fill=mismatchC, fill opacity=0.10, draw=none},
    bracket/.style={{Stealth[length=2.4pt, width=2.1pt]}-{Stealth[length=2.4pt, width=2.1pt]}, line width=0.55pt, inkC},
    timetick/.style={dash pattern=on 2pt off 1.5pt, tickC, line width=0.4pt},
    horizon/.style={line width=0.8pt, inkC},
    xilabel/.style={fill=white, draw=xiFrameC, line width=0.4pt, rounded corners=1.5pt, inner sep=1.7pt},
    xdot/.style={circle, inner sep=0.95pt, draw=none},
    muted/.style={text=mutedC},
    small/.style={font=\sml},
    zoombox/.style={draw=zoomC, line width=0.5pt, dash pattern=on 2.2pt off 1.4pt, rounded corners=1.5pt},
    pill/.style={fill=zoomC, text=white, font=\pil, rounded corners=1.5pt, inner xsep=2pt, inner ysep=1.3pt},
    levelset/.style={dash pattern=on 2.4pt off 1.6pt, line width=0.55pt, mutedC},
    naivept/.style={circle, draw=naiveC, line width=0.9pt, fill=white, inner sep=1.5pt},
    naivelbl/.style={text=naiveC},
    truept/.style={circle, inner sep=1.4pt, draw=none},
    correction/.style={line width=1.6pt, salC, -{Stealth[length=5pt, width=4.6pt]}},
    sallbl/.style={text=salC, font=\lblb},
    leader/.style={line width=0.35pt, mutedC},
    salleader/.style={line width=0.4pt, salC},
    spanH/.style={line width=1.8pt, plusC, line cap=round},
    connector/.style={line width=0.6pt, mutedC, -{Stealth[length=3.4pt, width=3pt]}},
    badge/.style={fill=badgeC, draw=coneC, line width=0.5pt, rounded corners=2pt, inner xsep=2.5pt, inner ysep=1.8pt, text=plusC},
    inset/.style={fill=white, draw=cardEdgeC, line width=0.5pt, rounded corners=2.5pt},
    lowcone/.style={fill=lowC, fill opacity=0.30, draw=none},
    lowline/.style={line width=0.8pt, lowC},
  ]
  \def\lbl{\sffamily\fontsize{7}{8.4}\selectfont}
  \def\lblb{\sffamily\bfseries\fontsize{7}{8.4}\selectfont}
  \def\ttl{\sffamily\bfseries\fontsize{8}{9.6}\selectfont}
  \def\sml{\sffamily\fontsize{6.2}{7.4}\selectfont}
  \def\pil{\sffamily\bfseries\fontsize{6}{7}\selectfont}
  \definecolor{inkC}{HTML}{1E293B}%
  \definecolor{plusC}{HTML}{1F4B99}%
  \definecolor{minusC}{HTML}{4A7FCB}%
  \definecolor{coneC}{HTML}{2B63C4}%
  \definecolor{salC}{HTML}{1A3FB5}%
  \definecolor{badgeC}{HTML}{E9EFFA}%
  \definecolor{guardC}{HTML}{047857}%
  \definecolor{mismatchC}{HTML}{E11D48}%
  \definecolor{naiveC}{HTML}{E11D48}%
  \definecolor{mutedC}{HTML}{64748B}%
  \definecolor{lowC}{HTML}{94A3B8}%
  \definecolor{cardC}{HTML}{F8FAFC}%
  \definecolor{cardEdgeC}{HTML}{E2E8F0}%
  \definecolor{bandC}{HTML}{EEF2F7}%
  \definecolor{fieldC}{HTML}{C3CCD8}%
  \definecolor{tickC}{HTML}{94A3B8}%
  \definecolor{xiFrameC}{HTML}{94A3B8}%
  \definecolor{zoomC}{HTML}{475569}%
  \def\To{2.00}\def\Xo{0.86}%
  \def\Th{12.8}%
  \def\mDa{0.4466*(1-exp(-1.0647*(\x-\To)))}
  \def\mBa{\Xo-\mDa}
  \def\mBb{2.2499+0.1*(\x-3.6891)+0.057*(\x-4)^2}
  \def\mNb{2.1+0.1*(\x-4)+0.05*(\x-4)^2}
  \def\mGa{\Xo+\mDa}
  \def\mGb{1.897+0.1*(\x-4.3928)+0.043*(\x-4)^2}
  \def\wT{0.60}
  \pgfmathsetmacro\xT{3.618*exp(-(\Th-8.6)/3.8)}
  \pgfmathsetmacro\lB{(\Th-8.141)/ln(3.6725/(\xT-\wT))}
  \pgfmathsetmacro\lG{(\Th-9.461)/ln(3.6861/(\xT+\wT))}
  \def\mBc{3.6725*exp(-(\x-8.141)/\lB)}
  \def\mNc{3.618*exp(-(\x-8.6)/3.8)}
  \def\mGc{3.6861*exp(-(\x-9.461)/\lG)}
  \def\tB{3.40}\def\xBm{0.5140}\def\xBp{2.2415}
  \def\tG{4.75}\def\xGm{1.2827}\def\xGp{1.9569}
  \def\xPre{1.2535}\def\xPost{0.4665}
  \def\gOne{\Xo+0.57087*(\x-4)-0.009684*(\x-4)^2}
  \def\gTwo{3.618-0.05*(\x-8.6)+0.15*(\x-8.6)^2}
  \def\zta{1.35}\def\ztb{5.95}\def\zxa{0.22}\def\zxb{1.80}
  \pgfmathsetmacro\bt{4.26/(\ztb-\zta)}
  \pgfmathsetmacro\bx{3.95/(\zxb-\zxa)}
  \def\sxB{0.4850}\def\syB{0.7745}
  \def\farrow#1#2#3{%
    \pgfmathsetmacro\fn{sqrt(\sxB^2+(\syB*(#3))^2)}%
    \pgfmathsetmacro\fdx{0.13*\sxB/\fn}%
    \pgfmathsetmacro\fdy{0.13*\syB*(#3)/\fn}%
    \draw[field] ($(#1,#2)+(-\fdx cm,-\fdy cm)$) -- ($(#1,#2)+(\fdx cm,\fdy cm)$);}
  \def\fan#1{#1*(1-exp(-1.1*\x))/0.9361}

  \path[use as bounding box] (0,0) rectangle (17.78,6.00);
  \path[card] (0.01,0.01) rectangle (4.66,5.99);
  \path[card] (5.12,0.01) rectangle (12.46,5.99);
  \path[card] (12.92,0.01) rectangle (17.77,5.99);
  \node[cardtitle] at (0.22,5.68) {(a)\enspace One hybrid transition ($\Xi_1$)};
  \node[cardtitle] at (5.34,5.68) {(b)\enspace Composing across hybrid transitions};
  \node[cardtitle] at (13.14,5.68) {(c)\enspace Empowerment-based control};
  \node[muted, small, anchor=west, inner sep=0pt] at (13.14,5.35) {\itshape maximize empowerment $\mathcal{E}_T$ (no task reward)};

  \pgfmathsetmacro\asx{0.20-\zta*\bt}
  \pgfmathsetmacro\asy{1.05-\zxa*\bx}
  \begin{scope}[shift={(\asx cm,\asy cm)}, x=\bt cm, y=\bx cm]
    \begin{scope}
      \clip[rounded corners=1.5pt] (\zta,\zxa) rectangle (\ztb,\zxb);
      \fill[white] (\zta,\zxa) rectangle (\ztb,\zxb);
      \fill[bandC] (\zta,\zxa) rectangle (4.00,\zxb);
      \fill[mismatch] (\tB,\zxa) rectangle (\tG,\zxb);
      \foreach \sty in {white, spread}
        \fill[\sty] plot[domain=\To:\tG, samples=60] (\x,{\mGa}) -- plot[domain=\tG:\tB, samples=12] (\x,{\gOne})
          -- plot[domain=\tB:\To, samples=60] (\x,{\mBa}) -- cycle;
      \foreach \sty in {white, ghostfill}
        \fill[\sty] plot[domain=\tB:4.0, samples=8] (\x,{\mBa}) -- plot[domain=4.0:\tB, samples=8] (\x,{\gOne}) -- cycle;
      \draw[guard] plot[domain=3.20:5.25, samples=20] (\x,{\gOne});
      \draw[levelset] (4.00,\zxa) -- (4.00,\zxb);
      \draw[lower] plot[domain=\To:\tB, samples=60] (\x,{\mBa});
      \draw[upper] plot[domain=\To:\tG, samples=60] (\x,{\mGa});
      \draw[nominal] (\To,\Xo) -- (4.0,\Xo);
      \draw[correction, shorten <=3.0pt, shorten >=1.8pt] plot[domain=4.0:\tG, samples=6] (\x,{\mGa});
      \draw[correction, shorten <=3.0pt, shorten >=1.8pt] plot[domain=4.0:\tB, samples=6] (\x,{\mBa});
      \node[circle, fill=inkC, inner sep=1.6pt] (xo) at (\To,\Xo) {};
      \node[truept, fill=minusC] at (\tB,\xBm) {};
      \node[truept, fill=plusC] at (\tG,\xGm) {};
      \node[truept, fill=inkC] at (4.00,\Xo) {};
      \node[naivept] (pre) at (4.00,\xPre) {};
      \node[naivept] (post) at (4.00,\xPost) {};
      \node[anchor=east, inner sep=1.5pt] at ($(xo)+(-0.10cm,0)$) {$x_0$};
      \node[naivelbl, anchor=south east] at ($(pre)+(-0.08cm,0.10cm)$) {pre-guard};
      \node[naivelbl, anchor=west] at ($(post)+(0.14cm,-0.02cm)$) {post-guard};
      \node[muted, anchor=south] at ($(3.30,\Xo)+(0,0.05cm)$) {nominal $\bar u$};
      \node[muted, anchor=north west, align=left] (coneL) at ($(\zta,\zxb)+(0.08cm,-0.07cm)$) {action-perturbation\\cone $\bar u\pm\delta u$};
      \draw[leader] ($(coneL.south west)+(0.42cm,0.03cm)$) -- (2.55,1.00);
      \node[guardlbl, anchor=east] at (3.12,0.345) {$g_1=0$};
      \node[sallbl, anchor=west, align=left, inner sep=2pt] (salL) at (4.38,0.875) {saltation\\[-1pt]correction};
      \draw[salleader] ($(salL.north west)+(0.05cm,-0.03cm)$) -- (4.36,1.255);
      \draw[salleader] ($(salL.south west)+(0.05cm,0.03cm)$) -- (3.72,0.502);
    \end{scope}
    \draw[zoombox] (\zta,\zxa) rectangle (\ztb,\zxb);
    \draw[bracket] ($(\tB,\zxb)+(0,0.20cm)$) -- ($(4.00,\zxb)+(0,0.20cm)$);
    \draw[bracket] ($(4.00,\zxb)+(0,0.20cm)$) -- ($(\tG,\zxb)+(0,0.20cm)$);
    \node[anchor=east, inner sep=2pt] at ($(\tB,\zxb)+(0,0.20cm)$) {$\delta\tau_1<0$};
    \node[anchor=west, inner sep=2pt] at ($(\tG,\zxb)+(0,0.20cm)$) {$\delta\tau_1>0$};
    \node[anchor=north, inner sep=0pt] at ($(\To,\zxa)+(0,-0.11cm)$) {$t_0$};
    \node[anchor=north, inner sep=0pt] at ($(4.00,\zxa)+(0,-0.11cm)$) {$\tau_1^\star$};
    \node[muted, anchor=north, inner sep=0pt] at ($(4.075,\zxa)+(0,-0.43cm)$) {mode mismatch};
  \end{scope}

  \begin{scope}[shift={(5.4518,1.05)}, x=\sxB cm, y=\syB cm]
    \fill[white] (0.45,0) rectangle (\Th,5.10);
    \fill[bandC] (0.45,0) rectangle (4.00,5.10);
    \fill[bandC] (8.60,0) rectangle (\Th,5.10);
    \fill[mismatch] (\tB,0) rectangle (\tG,5.10);
    \fill[mismatch] (8.141,0) rectangle (9.461,5.10);
    \fill[spread] plot[domain=\To:\tG, samples=40] (\x,{\mGa}) -- plot[domain=\tG:\tB, samples=12] (\x,{\gOne})
      -- plot[domain=\tB:\To, samples=40] (\x,{\mBa}) -- cycle;
    \fill[spread] plot[domain=\tB:8.141, samples=40] (\x,{\mBb}) -- plot[domain=8.141:\Th, samples=40] (\x,{\mBc})
      -- plot[domain=\Th:9.461, samples=40] (\x,{\mGc}) -- plot[domain=9.461:\tG, samples=40] (\x,{\mGb}) -- cycle;
    \foreach \t/\xx in {1.20/2.55, 2.55/2.80, 1.20/3.65, 2.55/3.80}
      {\pgfmathsetmacro\s{-0.78*tanh((\xx-\Xo)/1.2)} \farrow{\t}{\xx}{\s}}
    \foreach \t/\xx in {5.50/3.15, 6.60/3.42, 6.90/0.52, 7.55/1.98}
      {\pgfmathsetmacro\s{0.1+0.1*(\t-4)} \farrow{\t}{\xx}{\s}}
    \foreach \t/\xx in {10.50/0.50, 11.90/0.36, 10.65/3.95, 12.10/2.95}
      {\pgfmathsetmacro\s{-\xx/3.8} \farrow{\t}{\xx}{\s}}
    \draw[guard] plot[domain=3.20:5.10, samples=20] (\x,{\gOne});
    \draw[guard] plot[domain=7.2:9.95, samples=40] (\x,{\gTwo});
    \draw[timetick] (4.00,0) -- (4.00,5.10);
    \draw[timetick] (8.60,0) -- (8.60,5.10);
    \draw[lower] plot[domain=\To:\tB, samples=40] (\x,{\mBa});
    \draw[lower] plot[domain=\tB:8.141, samples=40] (\x,{\mBb}) -- plot[domain=8.141:\Th, samples=40] (\x,{\mBc});
    \draw[jump, minusC] (\tB,\xBm) -- (\tB,\xBp);
    \draw[upper] plot[domain=\To:\tG, samples=40] (\x,{\mGa});
    \draw[upper] plot[domain=\tG:9.461, samples=40] (\x,{\mGb}) -- plot[domain=9.461:\Th, samples=40] (\x,{\mGc});
    \draw[jump, plusC] (\tG,\xGm) -- (\tG,\xGp);
    \draw[nominal] (\To,\Xo) -- (4,\Xo);
    \draw[nominal] plot[domain=4:8.6, samples=40] (\x,{\mNb}) -- plot[domain=8.6:\Th, samples=40] (\x,{\mNc});
    \draw[jump, inkC, line width=0.75pt] (4.00,\Xo) -- (4.00,2.10);
    \foreach \pt in {(\tB,\xBm), (8.141,3.6725)} \node[xdot, fill=minusC] at \pt {};
    \foreach \pt in {(\tG,\xGm), (9.461,3.6862)} \node[xdot, fill=plusC] at \pt {};
    \foreach \pt in {(4.00,\Xo), (8.60,3.618)} \node[xdot, fill=inkC] at \pt {};
    \node[circle, fill=inkC, inner sep=1.2pt] at (\To,\Xo) {};
    \draw[spanH] ($(\Th,\xT-\wT)+(0.13cm,0)$) -- ($(\Th,\xT+\wT)+(0.13cm,0)$);
    \draw[->, line width=0.7pt, mutedC] (0.45,0) -- ($(\Th,0)+(0.40cm,0)$) node[right, inner sep=1.5pt, text=inkC] {$t$};
    \draw[->, line width=0.7pt, mutedC] (0.45,0) -- (0.45,5.30);
    \node[anchor=east, inner sep=1.5pt] at ($(0.45,4.86)+(-0.06cm,0)$) {$x$};
    \draw[horizon] (\Th,0) -- (\Th,5.10);
    \node[muted] at (1.93,4.70) {Mode 1};
    \node[muted] at (6.45,4.70) {Mode 2};
    \node[muted] at (11.13,4.70) {Mode 3};
    \node[xilabel] at (4.00,4.70) {$\Xi_1$};
    \node[xilabel] at (8.60,4.70) {$\Xi_2$};
    \draw[bracket] ($(\tB,5.10)+(0,0.20cm)$) -- ($(\tG,5.10)+(0,0.20cm)$) node[right, inner sep=2.5pt] {$\delta\tau_1$};
    \draw[bracket] ($(8.141,5.10)+(0,0.20cm)$) -- ($(9.461,5.10)+(0,0.20cm)$) node[right, inner sep=2.5pt] {$\delta\tau_2$};
    \draw[line width=0.6pt, mutedC] (\To,0) -- ($(\To,0)+(0,-0.06cm)$);
    \node[anchor=north, inner sep=0pt] at ($(\To,0)+(0,-0.11cm)$) {$t_0$};
    \node[anchor=north, inner sep=0pt] at ($(4.00,0)+(0,-0.11cm)$) {$\tau_1^\star$};
    \node[anchor=north, inner sep=0pt] at ($(8.60,0)+(0,-0.11cm)$) {$\tau_2^\star$};
    \node[anchor=north, inner sep=0pt] at ($(\Th,0)+(0,-0.11cm)$) {$T$};
    \node[muted, anchor=north, inner sep=0pt] at ($(4.00,0)+(0,-0.43cm)$) {state jump};
    \node[muted, anchor=north, inner sep=0pt] at ($(8.60,0)+(0,-0.43cm)$) {vector-field switch};
    \node[anchor=north, inner sep=0pt] at ($(4.00,0)+(0,-0.71cm)$) {$R_1$};
    \node[anchor=north, inner sep=0pt] at ($(8.60,0)+(0,-0.71cm)$) {$R_2=\mathrm{id}$};
    \node[guardlbl, anchor=west] at (6.06,1.30) {$g_1{=}\,0$};
    \node[guardlbl, anchor=east] at (7.05,4.02) {$g_2{=}\,0$};
    \draw[zoombox] (\zta,\zxa) rectangle (\ztb,\zxb);
    \node[pill, anchor=south east] at ($(\ztb,\zxa)+(-0.06cm,0.06cm)$) {(a)};
    \node[rotate=90, anchor=west, text=plusC, inner sep=0pt] at ($(\Th,\xT-\wT)+(0.36cm,-0.08cm)$) {hybrid sensitivity $\mathcal{J}_{\mathrm{hybrid}}$};
  \end{scope}

  \begin{scope}[yshift=-0.30cm]
  \begin{scope}[shift={(14.40,3.88)}]
    \fill[spread] plot[domain=0:2.50, samples=30] (\x,{0.04*\x+\fan{0.55}}) -- plot[domain=2.50:0, samples=30] (\x,{0.04*\x-\fan{0.55}}) -- cycle;
    \draw[upper] plot[domain=0:2.50, samples=30] (\x,{0.04*\x+\fan{0.55}});
    \draw[upper] plot[domain=0:2.50, samples=30] (\x,{0.04*\x-\fan{0.55}});
    \draw[line width=1.8pt, plusC, line cap=round] (2.50,0.10-0.55) -- (2.50,0.10+0.55);
    \node[small, text=plusC, align=center, inner sep=0pt] at (1.62,0.065) {high sensitivity\\to actions};
  \end{scope}
  \begin{scope}[shift={(14.40,3.00)}]
    \fill[lowcone] plot[domain=0:2.50, samples=30] (\x,{-0.03*\x+\fan{0.11}}) -- plot[domain=2.50:0, samples=30] (\x,{-0.03*\x-\fan{0.11}}) -- cycle;
    \draw[lowline] plot[domain=0:2.50, samples=30] (\x,{-0.03*\x+\fan{0.11}});
    \draw[lowline] plot[domain=0:2.50, samples=30] (\x,{-0.03*\x-\fan{0.11}});
    \draw[line width=1.8pt, mutedC, line cap=round] (2.50,-0.075-0.11) -- (2.50,-0.075+0.11);
  \end{scope}
  \draw[line width=0.9pt, plusC, -{Stealth[length=4pt, width=3.4pt]}, shorten >=2.2pt, shorten <=2.4pt] (13.62,3.44) -- (14.40,3.88);
  \draw[line width=0.9pt, mutedC, -{Stealth[length=4pt, width=3.4pt]}, shorten >=2.2pt, shorten <=2.4pt] (13.62,3.44) -- (14.40,3.00);
  \node[circle, fill=inkC, inner sep=1.6pt] at (13.62,3.44) {};
  \node[circle, fill=plusC, inner sep=1.2pt] at (14.40,3.88) {};
  \node[circle, fill=mutedC, inner sep=1.2pt] at (14.40,3.00) {};
  \node[anchor=east, inner sep=1.5pt] at (13.54,3.44) {$x_0$};
  \node[text=plusC, anchor=south east, inner sep=1pt] at (14.00,3.70) {$\hat u$};
  \node[muted, anchor=north east, inner sep=1pt] at (14.00,3.18) {$u'$};
  \node[text=plusC, font=\lblb, anchor=west, inner sep=0pt] (high) at (13.14,4.92) {High empowerment};
  \node[muted, font=\lblb, anchor=west, inner sep=0pt] (low) at (14.40,2.50) {Low empowerment};
  \node[muted, small, anchor=west, inner sep=0pt] at (14.40,2.20) {low sensitivity to actions};
  \end{scope}
  \path[inset] (13.08,0.14) rectangle (17.62,1.50);
  \node[text=plusC, inner sep=0pt, font=\fontsize{8}{9.6}\selectfont] at (15.35,1.10) {$\hat u=\arg\max_{u}\,\mathcal{E}_T(\mathcal{J}_{\mathrm{hybrid}})$};
  \node[muted, inner sep=0pt, font=\fontsize{8}{9.6}\selectfont] at (15.35,0.54) {$u'=\arg\max_{u}\,\mathcal{E}_T(\mathcal{J}_{\mathrm{naive}})$};

  \draw[connector] (4.71,3.00) -- (5.07,3.00);
  \node[muted, small, rotate=90, anchor=west, inner sep=0pt] at (4.89,3.22) {compose};
  \draw[connector] (12.51,3.00) -- (12.87,3.00);
  \node[muted, small, rotate=90, anchor=west, inner sep=0pt] at (12.69,3.22) {maximize};
\end{tikzpicture}
\par
    \def\@captype{figure}%
    \caption{\textbf{From one hybrid transition to empowerment-based control.}
    (a)~Perturbing the nominal action $\bar{u}$ by $\pm\delta u$ opens a trajectory cone around the nominal path. At the nominal crossing
    $\tau_1^\star$, the saltation matrix $\Xi_1$ shifts \emph{pre-guard} and \emph{post-guard} probes by $\delta\tau_1$ onto their
    true crossings on $g_1 = 0$.
    (b)~Over a horizon $T$, these corrections compose across arbitrary transitions, be they state jumps ($R_1$) or switches of the
    vector field alone (identity reset, $R_2 = \mathrm{id}$), and yield the hybrid action-to-state sensitivity $\mathcal{J}_{\mathrm{hybrid}}$ (Lemma~\ref{lem:k-transitions}).
    (c)~Empowerment $\mathcal{E}_T(\mathcal{J})$, the channel capacity~\eqref{eq:emp_def}, is computed from $\mathcal{J}$.
    Without a task reward, the controller applies the action that maximizes $\mathcal{E}_T$ of the subsequent state, $\hat{u}$ with $\mathcal{J}_{\mathrm{hybrid}}$ and $u'$ with the uncorrected $\mathcal{J}_{\mathrm{naive}}$.}%
    \label{fig:multi_transition}%
    \vskip 0.8\baselineskip}%
  \@tempcnta=\dimexpr\ht\teaserbox+\dp\teaserbox\relax
  \divide\@tempcnta by \baselineskip \advance\@tempcnta by 1
  \vbox to \@tempcnta\baselineskip{\box\teaserbox\vfil}}
\makeatother

\maketitle
\thispagestyle{empty}
\pagestyle{empty}

\begin{abstract}
\emph{Empowerment} is an information-theoretic, reward-free objective for \emph{intrinsically motivated} behavior. It measures
how much an agent's actions can change its future state. In continuous systems, estimating it reduces to a sensitivity analysis
of the future state with respect to the control actions, which is straightforward when the dynamics are smooth. In contact-rich
settings such as legged locomotion, however, the sensitivity must be propagated through hybrid events, where a control perturbation also
shifts the time of each contact. Even soft-contact simulators suffer from this timing effect. For a single impact, the saltation matrix from hybrid-systems theory provides the correction.
We extend this correction to an arbitrary number of contact events, over which it compounds. For a bouncing ball with a closed-form sensitivity, the correction reduces the error of such a simulator at ten bounces by a factor of
$1440$. For a pendulum swinging through fluid strata,
the saltation-corrected empowerment estimate converges onto the Blahut--Arimoto capacity of the nonlinear channel as the output noise
shrinks ($0.004$\,nats), while the uncorrected estimate does not ($0.23$\,nats). Finally, a walker on a hill with a tethered
payload, selecting actions greedily by saltation-corrected empowerment, climbs the hill without external reward, whereas under the
uncorrected estimate it falls at the foot of the hill in every run.
Project page: {\color{magenta}\url{https://empowerment-in-hybrid-dynamics.netlify.app}}

\end{abstract}

\section{Introduction}
\label{sec:intro}

Deploying autonomous agents in contact-rich environments, such as legged locomotion~\cite{lee2020learning}
and interaction with unstructured terrain~\cite{miki2022learning}, remains a defining challenge of embodied AI~\cite{kroemer2021review, savva2019habitat}. Breaking smooth dynamics, contacts introduce abrupt
discontinuities. The dynamics change the instant a foot touches the ground. Agents that plan or estimate in such environments must
reason explicitly about these discontinuities, or each contact becomes a source of modeling error that downstream methods
inherit.

Hybrid systems formalize the contact-rich setting as continuous flow punctuated by discrete guard events
that trigger instantaneous resets~\cite{hiskens2002trajectory}, such as the velocity reversal at impact. Naively differentiating through a reset, however, treats the
contact time as fixed. It ignores that any control perturbation also shifts when the guard is crossed, altering the duration the
trajectory spends in each mode. The \emph{saltation matrix}~\cite{kong2024saltation} adds this missing timing-shift term to the reset
Jacobian (Fig.~\ref{fig:multi_transition}(a)). This correction has proven effective for iLQR on piecewise-smooth dynamics~\cite{kong2021ilqr}, the salted Kalman filter
for state estimation through contact~\cite{kong2021salted}, and robust nonlinear MPC for legged
locomotion~\cite{katayama2024robustifying}.

Widely used simulators such as MuJoCo \cite{todorov2012mujoco} have no resets. Their contacts are soft, so bodies interpenetrate while the contact force builds up,
and policies trained this way still transfer to hardware \cite{zakka2025mujoco}. Nevertheless, the hybrid treatment remains necessary for their derivatives.
The state is continuous at touchdown, but the contact force switches on there, so the vector field jumps, and plain autodiff of the simulator misses the difference.

One of the applications for sensitivity analysis that requires taking contact events into account turns out to be \emph{intrinsic
motivation}. Intrinsic motivation constitutes a family of methods and objectives to produce agent behavior that are not based on
explicit externally specified rewards, but rather induced by the agent's coupling to its own sensorimotor
dynamics~\cite{oudeyer2007intrinsic, eysenbach2018diversity, cao2025causal}. Among these,
\emph{empowerment}~\cite{klyubin2005empowerment, salge2014empowerment} stands out for its information-theoretic crispness. It
quantifies the controllable influence an agent exerts over its own fate, formalized as the channel capacity between its future
actions and its future state. Empowerment has been extended to continuous control~\cite{jung2011empowerment} and recently placed on
firmer theoretical footing for dynamical control systems~\cite{prxpaper}. Estimating it in continuous state-action spaces reduces to
a \emph{sensitivity analysis}. One needs the Jacobian of the final state with respect to the action sequence, which yields the
empowerment value through the formalism for the linear Gaussian channel capacity.

The quality of the estimate inherits the fidelity of that Jacobian. This empowerment estimator relies on the assumption of smooth
dynamics which is violated whenever the system makes contact. For this reason, we adopt the saltation matrix formalism from hybrid systems
theory which allows, for the first time, to compute and use empowerment in contact-rich environments.
Empowerment needs the Jacobian of a whole horizon, which may contain many events, whereas the saltation matrix corrects a single one.
We extend this correction to many events, and the resulting Jacobian is the core of this paper. It is not tied to empowerment, and any
method that differentiates a rollout through multiple events can use it.

We make four contributions:
\begin{itemize}
    \item \textbf{Closed-form sensitivity} through an arbitrary number of contact events (Lemma~\ref{lem:k-transitions}).
    \item \textbf{Saltation-corrected empowerment}, with instantaneous resets in a hybrid automata simulator and soft contact in MuJoCo
    MJX~\cite{todorov2012mujoco, zakka2025mujoco}.
    \item \textbf{Validation against ground truth}, namely a ball with a closed-form sensitivity, perturbed rollouts of a hybrid pendulum, and the
    Blahut--Arimoto capacity~\cite{blahut1972computation}.
    \item \textbf{Reward-free behavior}, in which a bipedal walker climbs a hill with a payload under the saltation-corrected empowerment, while it falls over
    under the uncorrected one.
\end{itemize}

\section{Background}
\label{sec:background}

Table~\ref{tab:notation} summarizes the notation shared across sections. Symbols specific to one experiment or appendix are introduced
where they are used.

\begin{table}[t]
  \caption{Notation}
  \label{tab:notation}
  \centering
  \footnotesize
  \begin{tabular}{@{}ll@{}}
  \toprule
  $x(t)$, $u(t)$ & state, control \\
  $t_0$, $T$ & start and end of the horizon, $t_0 = 0$ unless stated \\
  $u(\cdot)$ & control trajectory over the horizon $[t_0, T]$ \\
  $u_i$, $N$ & control at step $i$, number of control steps \\
  $\bar u$, $\delta u$, $\delta x$ & nominal control, control perturbation, state perturbation \\
  $\phi$ & flow map to the final state $x(T)$ \\
  $\der{a}{b}$ & derivative of $b$ with respect to $a$ \\
  $\der{u(\cdot)}{\phi}$ & action-to-state Jacobian \\
  $A_i$, $B_i$ & state and action Jacobians of step $i$ \\
  $\E$ & empowerment \\
  $P$, $\sigma$ & power budget, standard deviation of the output noise \\
  \midrule
  $f_q$ & vector field of mode $q$ \\
  $I$, $J$ & modes before and after a transition \\
  $g$, $R$ & guard, reset map \\
  $\tau$, $\delta\tau$ & transition time, its shift under a perturbation \\
  $x^-$, $x^+$ & state just before and just after a transition \\
  $(\cdot)^-$, $(\cdot)^+$ & evaluated at $x^-$, $x^+$, as in $g^-$, $R^-$, $f_I^-$, $f_J^+$ \\
  $\Xi$ & saltation matrix \\
  $\tau_k$, $\Xi_k$ & time and saltation matrix of transition $k$ of $K$ \\
  $\phi_k$, $\Phi_k$ & smooth flow before $\tau_k$, its state-transition matrix \\
  \bottomrule
  \end{tabular}
\end{table}

\subsection{Empowerment in Continuous Domains}
\label{sec:bg_empowerment}

Empowerment is an information-theoretic, task-agnostic measure of an agent's influence over its own future. Formally, it is defined
as the Shannon channel capacity from a control trajectory $u(\cdot)$, applied over a time interval $[t_0, T]$, to the resulting state
$x(T)$, conditioned on the initial state $x(t_0)$ \cite{prxpaper}:
\begin{equation}
\label{eq:emp_def}
    \mathcal{E}_T\bigl(x(t_0)\bigr) \;=\; \max_{p(u(\cdot)|x(t_0))} \, \mathcal{I}\bigl(u(\cdot);\, x(T) \,\big|\, x(t_0)\bigr),
\end{equation}
where $\mathcal{I}$ is the mutual information, which can be expanded as
the difference of state entropies:
\begin{equation}
\begin{split}
    \mathcal{I}\bigl(u(\cdot);\, x(T) \,\big|\, x(t_0)\bigr) \;=\; & \mathcal{H}\bigl(x(T) \mid x(t_0)\bigr) \\
    & - \mathcal{H}\bigl(x(T) \mid u(\cdot),\, x(t_0)\bigr).
\end{split}
\end{equation}

The first term, $\mathcal{H}(x(T) \mid x(t_0))$, represents the diversity of possible future states the agent can reach under a given
distribution over the control trajectories $u(\cdot)$. The second term, $\mathcal{H}(x(T) \mid u(\cdot), x(t_0))$, encapsulates the
residual uncertainty in the outcome once a specific control trajectory is chosen (e.g., due to environmental stochasticity or
transition noise). Thus, empowerment
measures the maximum volume of distinctly targetable future
configurations when starting at a state $x(t_0)$ (while taking noise into account). Said informally, it is a measure for ``how many'' potential options an agent has
going forward from $x(t_0)$ over the interval $[t_0, T]$. To use it as intrinsic motivation, the agent acts at each time as to
greedily maximize empowerment $\mathcal{E}_T\bigl(x\bigr)$ at the next timestep of its behavior. Empowerment has been put forward as a
general principle for curiosity-driven behavior and self-organized agency~\cite{oudeyer2007intrinsic}, avoiding the well-known
pitfalls of hand-crafted reward design~\cite{booth2023perils}.

In continuous state-action spaces, the exact computation of empowerment is generally intractable. Instead, it is typically estimated
via a linear-response approximation~\cite{jung2011empowerment,catenacci-volpi16:_comput_empow_auton_under_vehic,prxpaper},
linearizing the system dynamics around a nominal trajectory. Let $\phi$ denote the flow map taking the initial state to $x(T) =
\phi\bigl(t_0,\, T,\, u(\cdot),\, x(t_0)\bigr)$. Under this approximation, the effect of small control perturbations on the final
state is wholly governed by the action-to-state Jacobian $\der{u(\cdot)}{\phi}$. Discretizing $u(\cdot)$ into $N$ steps $(u_0, \ldots,
u_{N-1})$, the state advances from $x_0 = x(t_0)$ to $x_N = x(T)$ by a one-step map $F$:
\begin{equation}
\label{eq:step}
    x_{i+1} = F(x_i, u_i), \quad A_i = \der{x_i}{F}, \quad B_i = \der{u_i}{F}.
\end{equation}
As long as the underlying dynamics are \emph{smooth}, each column of $\der{u(\cdot)}{\phi}$ follows from the chain rule by
accumulating the per-step state and action Jacobians $A_i$ and $B_i$:
\begin{equation}
\label{eq:sensitivity}
    \der{u_i}{\phi} \;=\; \Biggl(\prod_{j=i+1}^{N-1} A_{j}\Biggr) B_i.
\end{equation}

Stacking these columns gives the action-to-state Jacobian in explicit form:
\begin{equation}
\label{eq:sensitivity_matrix}
\begin{split}
    \der{u(\cdot)}{\phi} \;&=\; \begin{bmatrix} \der{u_0}{\phi} & \cdots & \der{u_{N-2}}{\phi} & \der{u_{N-1}}{\phi} \end{bmatrix} \\
    \;&=\; \begin{bmatrix}
        \displaystyle\Bigl(\prod_{j=1}^{N-1} A_{j}\Bigr) B_0
        & \cdots
        & A_{N-1}\, B_{N-2}
        & B_{N-1}
    \end{bmatrix}.
\end{split}
\end{equation}

Under this linearization, computing empowerment reduces to determining the capacity of a multi-dimensional linear Gaussian channel.
The final state is observed with a resolution limited by additive noise,
\begin{equation}
\label{eq:channel}
    y \;=\; x(T) + \sigma\, \xi, \qquad \xi \sim \mathcal{N}(0, \mathbf{I}),
\end{equation}
and the control is limited in power, $\mathbb{E} \sum_{i=0}^{N-1} \|u_i\|^2 \le P$. Without either limit, the maximum in~\eqref{eq:emp_def} would be unbounded.
As detailed in~\cite{prxpaper}, the optimal control distribution $p(u(\cdot))$ subject to this power constraint
is found by applying the standard \emph{water-filling} algorithm over the singular values $s_j$ of $\der{u(\cdot)}{\phi}$:
\begin{equation}
\label{eq:waterfilling}
    \E \;\approx\; \max_{P_j \ge 0,\; \sum_j P_j \le P} \;\; \frac{1}{2} \sum_j \log\Bigl(1 + \frac{s_j^2\, P_j}{\sigma^2}\Bigr),
\end{equation}
in nats, with $P_j$ the power allocated to the $j$-th singular direction. The estimate depends on $P$ and $\sigma$ only through $P / \sigma^2$, and we set
$\sigma = 1$ unless stated otherwise. This cleanly allocates the available
control effort to the most sensitively controllable directions of the state space, maximizing the agent's controllable future.

This sensitivity-based empowerment maximization reproduces canonical stabilizing behaviors in smooth dynamical systems without any
external reward~\cite{prxpaper}. However, as soon as the system is hybrid, as in many contact-rich robotic systems, the chain-rule
estimate of $\der{u(\cdot)}{\phi}$ ceases to be correct across mode transitions.

\subsection{Hybrid Dynamical Systems and the Saltation Matrix}
\label{sec:bg_hybrid}

A controlled hybrid dynamical system on $\mathbb{R}^n$ interleaves smooth evolution with discrete local non-smooth transitions between
\emph{modes} with possibly different dynamics. For an ordered pair of sequentially visited modes $(I, J)$ with domains $\mathcal{D}_I,
\mathcal{D}_J \subseteq \mathbb{R}^n$ and smooth vector fields $f_I, f_J$, the state evolves as
\begin{equation}
    \dot{x}(t) \;=\; f_q\bigl(x(t),\, u(t)\bigr), \quad x(t) \in \mathcal{D}_q,
    \quad q \in \{I, J\},
\end{equation}
inside a mode, until it reaches the \emph{guard} (transition) surface $g(t, x) = 0$, which may additionally move in time ($g(x) = 0$ when it does not). The
transition time $\tau$ is the time at which the trajectory reaches it, i.e.\ for which $g(\tau, x^-) = 0$, where $x^-$ is the pre-transition state. The \emph{reset} map $R$ then gives the post-transition state,
\begin{equation}
    x^+ \;=\; R(\tau,\, x^-),
\end{equation}
after which evolution follows $f_J$. In rigid-body robotics, modes index the set of active contacts, guards encode changes in the
contact state (impact, liftoff, stick-to-slip, slip-to-stick), and reset maps encode the impulsive velocity changes prescribed by the
impact law. We write $R^-, g^-$ for $R, g$ evaluated at $(\tau, x^-)$. Note that we apply the pre- and post-transition indicator ``-''
and ``+'' index to the state, not the time.

Because $\tau$ is defined implicitly by the guard, it is in fact a functional of the control. As a consequence, perturbing $u(\cdot)$ shifts $\tau$, and
different perturbed trajectories spend different durations in a given mode before and after the transition. A naive chain rule through
$R$ would miss this timing variation.

Fig.~\ref{fig:multi_transition}(a) depicts this geometry at one transition, with guard $g_1$ and nominal crossing time $\tau_1^\star$, a
star marking nominal values. A cone of action-perturbed trajectories (black, nominal, and blue, perturbed) meets the guard. At the time
$\tau_1^\star$, however, the perturbed ones lie on the level set $\{t=\tau_1^\star\}$ (dashed line) and not on the guard
$g_1(x)=0$. Some have not yet crossed, and others extend past it. Recovering the correct
linearization requires shifting the transition time for each probe by the perturbation-induced time shift $\delta\tau$ to its true
crossing of the guard.

The correct first-order object is the \emph{saltation matrix}~\cite{hiskens2002trajectory, kong2024saltation}:
\begin{equation}
\label{eq:saltation_bg}
    \Xi = \der{x}{R^-} +
    \frac{\bigl(f_J^+ - \der{t}{R^-} - \der{x}{R^-}\,f_I^-\bigr)\,\der{x}{g^-}}
         {\der{t}{g^-} + \der{x}{g^-}\,f_I^-},
\end{equation}
with $f_I^- = f_I(x^-)$ and $f_J^+ = f_J(x^+)$. It replaces the naive reset Jacobian $\der{x}{R^-}$ in the variational equation at the
transition, mapping a pre-impact isochronic perturbation $\delta x^-$ (i.e.\ a perturbation at nominal contact time $\tau$ not corrected
for the shift) to its correct post-impact image. The perturbation shifts the crossing time by
\begin{equation}
\label{eq:shift}
    \delta\tau \;=\; -\,\frac{\der{x}{g^-}\,\delta x^-}{r}, \qquad r \;=\; \der{t}{g^-} + \der{x}{g^-}\,f_I^-,
\end{equation}
and the second term in~\eqref{eq:saltation_bg} is the correction to the state that this shift induces, the difference of the two vector fields
times $\delta\tau$. The denominator, the \emph{crossing rate} $r$ (the guard's time-derivative along the flow), is nonzero by
transversality.

$\Xi$ is the correct \emph{local} linearization at a single impact, but contact-rich trajectories cross many guards in succession,
and their global Jacobian is a \emph{multiplicative composition} over every transition along the horizon. A naive Jacobian that omits
$\Xi$ at any single contact does not merely incur a bounded local error. Each subsequent smooth flow propagates that error forward, and
each subsequent contact may compound it again.

\section{Proposed Method}
\label{sec:proposed}

We now derive an action-to-state Jacobian that remains valid across the discontinuous mode transitions of multiple-contact dynamics. Fig.~\ref{fig:multi_transition}(b) illustrates the timing shift across multiple contacts. The action-perturbation cone
fans out at each impact, with the time shift $\delta\tau_k$ at the $k$-th contact inherited from the state perturbation accumulated through prior contacts. Inserting the
saltation matrix~\eqref{eq:saltation_bg} into the gradient graph at every guard crossing repairs this omission, yielding a globally
consistent sensitivity that stitches the smooth intra-mode Jacobians together with the discrete contact updates at the correct timings.
Plugging it into the capacity estimator of Section~\ref{sec:bg_empowerment} gives \emph{saltation-corrected
empowerment}.

\subsection{Sensitivity Across Multiple Transitions}\label{sec:method:main}

As in Section~\ref{sec:bg_empowerment}, we seek the action-to-state Jacobian $\der{u(\cdot)}{\phi}$. What differs is the
trajectory, which now crosses an arbitrary number of contact transitions. The general $K$-transition sensitivity is captured by the following lemma, which we prove by induction in \S\ref{sec:method:proof}.

\begin{lemma}[Saltation-corrected sensitivity]\label{lem:k-transitions}\mbox{}\\
Let a controlled hybrid trajectory pass through $K$ transitions at times $\tau_1, \dots, \tau_K$ satisfying $t_0 < \tau_1 < \cdots <
\tau_K < T$, each crossed transversally ($r \neq 0$ in~\eqref{eq:shift}), with smooth flow $\phi_k$ on the arc preceding $\tau_k$ ($\phi_{K+1}$ on the final arc to $T$) and reset $R_k$ at $\tau_k$.
With $\tau_0 := t_0$, $\tau_{K+1} := T$ and $x_0^+ := x(t_0)$,
\begin{equation}
\label{eq:arcs}
\begin{aligned}
    x_k^- & {} = \phi_k\bigl(\tau_{k-1},\, \tau_k,\, u(\cdot),\, x_{k-1}^+\bigr), \\
    x_k^+ & {} = R_k(\tau_k,\, x_k^-) \quad (1 \le k \le K),
\end{aligned}
\end{equation}
and $x(T) = x_{K+1}^-$. Let $\Phi_k = \der{x_{k-1}^+}{\phi_k}$ be the state-transition matrix
of arc $k$ (the derivative of its end state with respect to its start state), $\der{u(\cdot)}{\phi_k}$ its derivative in the control alone, start
state and both times held fixed, and $\Xi_k$ the saltation matrix at transition
$\tau_k$. Then the first-order sensitivity of the final state to the control trajectory is a sum with one term per arc,
\begin{equation}\label{eq:K-transitions}
    \boxed{
    \der{u(\cdot)}{\phi} \;=\; \sum_{k=1}^{K+1}\Biggl(\prod_{m=k}^{K} \bigl[\Phi_{m+1}\,\Xi_m\bigr]\Biggr)\der{u(\cdot)}{\phi_k}
    }
\end{equation}
where $\prod_{m=k}^{K} \bigl[\Phi_{m+1}\,\Xi_m\bigr] = \Phi_{K+1}\,\Xi_K \cdots \Phi_{k+1}\,\Xi_k$, the empty product ($k = K{+}1$) equals the identity, later transitions multiply from the left, and each $\Xi_k$ is determined
by the guard, reset map, and dynamics at the $k$-th transition.
\end{lemma}

\noindent Equation~\eqref{eq:K-transitions} is the saltation-corrected action-to-state Jacobian, and its product structure shows that the
error can compound. Replacing any single $\Xi_m$ with the naive reset Jacobian $\der{x}{R^-}$ introduces a timing error that propagates across all
subsequent contacts. In discrete time,~\eqref{eq:K-transitions} is the chain rule~\eqref{eq:sensitivity} with one change. Wherever the
product of the $A_j$ passes a transition, a factor $\Xi_m$ is inserted. Note that while this Jacobian is derived with an eye to
empowerment, it plugs directly into any other method that requires trajectory Jacobians on contact-rich dynamics.

\subsection{Proof}\label{sec:method:proof}
We prove Lemma~\ref{lem:k-transitions} by induction on the number of transitions $K$. The ``$-$'' and ``$+$'' superscripts follow the
pre-/post-transition evaluation convention of \S\ref{sec:bg_hybrid}. The base case ($K=1$) produces the explicit form of the saltation
matrix, and the inductive step shows that adding one more impact prepends a new saltation factor.

\paragraph{Base case ($K=1$)}
Consider a single transition from $\mathcal{D}_I$ to $\mathcal{D}_J$ at time $\tau$, governed by guard $g(\tau, x^-) = 0$ and reset $x^+ =
R(\tau, x^-)$, with smooth flows $\phi_I, \phi_J$ on the two arcs. Compose the three stages of the hybrid flow:
\begin{equation}\label{eq:hybrid-compose}
    \phi = \phi_J\!\Bigl(\tau,\, T,\, u(\cdot),\; R\bigl(\tau,\;\phi_I(t_0,\, \tau,\, u(\cdot),\, x(t_0))\bigr)\Bigr).
\end{equation}
The transition time $\tau$ enters here three times, as the end of the first arc, in the reset, and as the start of the second arc. Ending an
arc later moves its end state along the vector field, $\der{\tau}{\phi_I} = f_I^-$, and starting an arc later from the same state removes
the motion at its start, $\der{\tau}{\phi_J} = -\Phi_J\, f_J^+$, with $\Phi_J$ the state-transition matrix of the second arc.
Differentiating~\eqref{eq:hybrid-compose} with respect to $u(\cdot)$, the chain rule then gives
\begin{equation}\label{eq:chain}
\begin{split}
    \der{u(\cdot)}{\phi} \;=\; {} & \der{u(\cdot)}{\phi_J} + \Phi_J \Bigl[\der{x}{R^-}\,\der{u(\cdot)}{\phi_I} \\
    & {} + \bigl(\der{t}{R^-} + \der{x}{R^-}\, f_I^- - f_J^+\bigr)\,\der{u(\cdot)}{\tau}\Bigr],
\end{split}
\end{equation}
with $\der{u(\cdot)}{\tau}$ still unknown. The guard condition $g\bigl(\tau,\, \phi_I(t_0, \tau, u(\cdot), x(t_0))\bigr) = 0$ holds along
every perturbed trajectory, and its derivative in $\tau$ is the crossing rate $r = \der{t}{g^-} + \der{x}{g^-}\, f_I^-$, nonzero at a
transversal crossing. The implicit function theorem then gives
\begin{equation}\label{eq:tau-u}
    \der{u(\cdot)}{\tau} \;=\; \frac{-\der{x}{g^-}\,\der{u(\cdot)}{\phi_I}}
    {\der{t}{g^-} + \der{x}{g^-}\, f_I^-}.
\end{equation}
Substituting~\eqref{eq:tau-u} into~\eqref{eq:chain}, the bracket becomes $\Xi\,\der{u(\cdot)}{\phi_I}$ with $\Xi$
exactly~\eqref{eq:saltation_bg}:
\begin{equation}\label{eq:salt-factor}
    \der{u(\cdot)}{\phi} \;=\; \der{u(\cdot)}{\phi_J} \;+\; \Phi_J\,\Xi\,\der{u(\cdot)}{\phi_I}.
\end{equation}
This matches Lemma~\ref{lem:k-transitions} for $K=1$.

\paragraph{Inductive step}
Assume Equation~\eqref{eq:K-transitions} holds for $K$ transitions, and consider a trajectory with $K+1$. Let
$x^-_{K+1}$ be the state just before $\tau_{K+1}$, the end of the composite flow through the first $K$ transitions. The base case
used only two properties of its first arc, the motion $f_I^-$ of its end state when it ends later and its sensitivity
$\der{u(\cdot)}{\phi_I}$ at a fixed end time. The composite flow has both properties, since $\tau_{K+1}$ enters it only as the end of its last arc and
its sensitivity at fixed $\tau_{K+1}$ is the inductive hypothesis. The base-case factorization~\eqref{eq:salt-factor} therefore applies
with $x^-_{K+1}$ in place of $\phi_I$ and $\phi_{K+2}$ in place of $\phi_J$:
\begin{equation}
    \der{u(\cdot)}{\phi} \;=\; \der{u(\cdot)}{\phi_{K+2}}
    \;+\; \Phi_{K+2}\,\Xi_{K+1}\,\der{u(\cdot)}{x^-_{K+1}}.
\end{equation}
Substituting the inductive hypothesis for $\der{u(\cdot)}{x^-_{K+1}}$, each of its products gains the factor
$\Phi_{K+2}\,\Xi_{K+1}$ on the left and $\der{u(\cdot)}{\phi_{K+2}}$ is the new term with the empty product, which is
Equation~\eqref{eq:K-transitions} with $K$ replaced by $K+1$. \hfill$\square$

\section{Experiments}
\label{sec:experiments}
We evaluate our method on a ball bouncing between two walls, for which the exact sensitivity is known in closed form,
on a pendulum swinging through fluid strata, simple enough to compute its Blahut--Arimoto capacity as a ground truth for the empowerment,
and a bipedal walker on an uphill slope, a contact-rich setting of much higher complexity than the previous two.

We use two simulators. A hybrid-automaton simulator which has explicit guards and resets, and
MuJoCo MJX~\cite{todorov2012mujoco, zakka2025mujoco} for which contacts are soft and nothing resets, so $\der{x}{R^-} = \mathbf{I}$,
and the event is a touchdown, where a contact force switches on. In both, the two rules we compare are derivative rules of the
simulation step, so a step's trajectory is the same under either and only its derivative differs at a transition. The \std\ rule, which is what the
plain autodiff of a simulator computes, keeps only the reset Jacobian $\der{x}{R^-}$ of the saltation matrix~\eqref{eq:saltation_bg}, while the \sal\ rule
applies the whole of $\Xi$.

\begin{figure}[t]
  \centering
  \resizebox{\columnwidth}{!}{\begin{tikzpicture}[
    x=1cm, y=1cm, >={Stealth[length=3.4pt, width=3pt]}, line cap=butt, line join=round,
    every node/.style={font=\scriptsize, text=ink, inner sep=1.2pt},
    ttl/.style={font=\footnotesize\bfseries, anchor=base west, inner sep=0pt},
    ax/.style={ink!80, line width=0.45pt},
    tr/.style={ink, line width=0.9pt},
    guide/.style={ink!45, line width=0.4pt, dash pattern=on 1.6pt off 1.4pt},
    face/.style={ink!75, line width=0.7pt},
    ball/.style={fill=ballC, draw=ink!75, line width=0.45pt},
    note/.style={font=\scriptsize, text=slate, inner sep=1.2pt},
  ]
  \definecolor{ink}{HTML}{22262B}
  \definecolor{slate}{HTML}{56626C}
  \definecolor{ctrl}{HTML}{00829B}
  \definecolor{wallC}{HTML}{DEDCD4}
  \definecolor{bandC}{HTML}{F1F0EC}
  \definecolor{ballC}{HTML}{C9CED3}
  \definecolor{sinkC}{HTML}{8C949C}
  \input{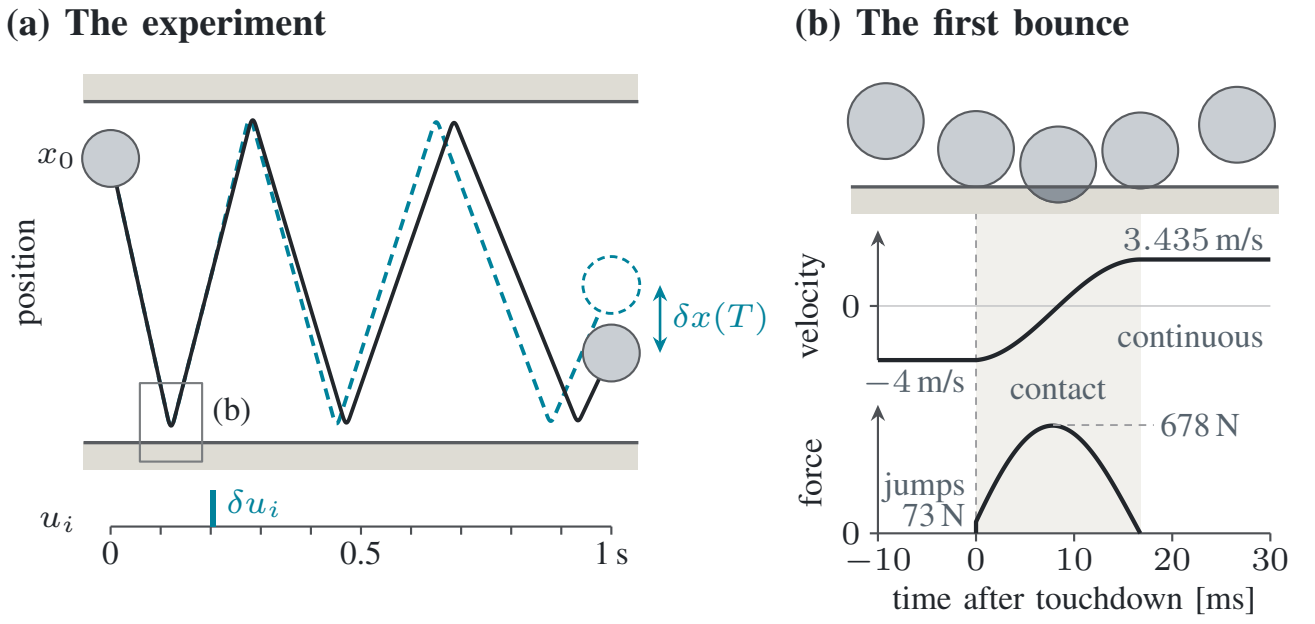}
  \def\sx{3.7}\def\sy{4.2}\def\rb{0.21}
  \begin{scope}[shift={(0.78, 1.93)}]
    \node[ttl] at (-0.78, 1.75) {(a) The experiment};
    \fill[wallC] (-0.2, 1.26) rectangle (\sx + 0.2, 1.46);
    \fill[wallC] (-0.2, -1.26) rectangle (\sx + 0.2, -1.46);
    \draw[face] (-0.2, 1.26) -- (\sx + 0.2, 1.26);
    \draw[face] (-0.2, -1.26) -- (\sx + 0.2, -1.26);
    \begin{scope}[x=\sx cm, y=\sy cm]
      \draw[ctrl, line width=0.8pt, dash pattern=on 2.4pt off 1.5pt] plot coordinates {\bsPer};
      \draw[ink, line width=0.8pt] plot coordinates {\bsNom};
      \draw[ball] (0, \bsStart) circle (\rb cm);
      \draw[fill=white, draw=ctrl, line width=0.6pt, dash pattern=on 1.6pt off 1.1pt] (1, \bsEndPer) circle (\rb cm);
      \draw[ball] (1, \bsEndNom) circle (\rb cm);
    \end{scope}
    \node[anchor=east] at (-0.2, {\sy*\bsStart}) {$x_0$};
    \node[rotate=90] at (-0.62, 0) {position};
    \draw[ctrl, line width=0.55pt, <->] (\sx + 0.36, {\sy*\bsEndNom}) -- (\sx + 0.36, {\sy*\bsEndPer});
    \node[anchor=west, text=ctrl] at (\sx + 0.4, {\sy*0.5*(\bsEndNom+\bsEndPer)}) {$\delta x(T)$};
    \begin{scope}[shift={(0, -1.88)}]
      \draw[ax] (0, 0) -- (\sx, 0);
      \foreach \k in {0, 0.1, ..., 1.001} \draw[ax] ({\sx*\k}, 0) -- ({\sx*\k}, -0.06);
      \foreach \k/\s in {0/0, 0.5/0.5, 1/{1\,s}} \node[anchor=north] at ({\sx*\k}, -0.06) {\s};
      \fill[ctrl] ({\sx*\bsPushA}, 0) rectangle ({\sx*\bsPushB}, 0.27);
      \node[anchor=west, text=ctrl] at ({\sx*\bsPushB + 0.03}, 0.17) {$\delta u_i$};
      \node[anchor=east] at (-0.2, 0.03) {$u_i$};
    \end{scope}
    \draw[ink!60, line width=0.45pt] ({\sx*\bsHit - 0.2}, -1.4) rectangle ({\sx*\bsHit + 0.26}, -0.82);
    \node[anchor=west, inner sep=2pt] at ({\sx*\bsHit + 0.26}, -1.03) {(b)};
  \end{scope}
  \def\tw{2.9}\def\px{0.0725}\def\pr{0.28}\def\yw{2.56}\def\yv{1.68}\def\vs{0.1}
  \begin{scope}[shift={(6.45, 0)}]
    \pgfmathsetmacro\tz{-\px*(\bsWa)}
    \node[ttl] at (-0.62, 3.68) {(b) The first bounce};
    \fill[bandC] (\tz, 0) rectangle ({\tz + \px*\bsTau}, \yw);
    \fill[wallC] (-0.2, {\yw - 0.2}) rectangle ({\tw + 0.06}, \yw);
    \draw[guide] (\tz, 0) -- (\tz, {\yw - 0.2});
    \foreach \t/\p in \bsSoftBalls {
      \draw[ball] ({\tz + \px*\t}, {\yw + \pr + 5.6*\p}) circle (\pr);
      \begin{scope}
        \clip (0, {\yw - 0.6}) rectangle (\tw, \yw);
        \draw[ball, fill=sinkC] ({\tz + \px*\t}, {\yw + \pr + 5.6*\p}) circle (\pr);
      \end{scope}
    }
    \draw[face] (-0.2, \yw) -- ({\tw + 0.06}, \yw);
    \begin{scope}[shift={(0, \yv)}]
      \draw[ink!28, line width=0.3pt] (0, 0) -- (\tw, 0);
      \draw[ax, ->] (0, {-4*\vs}) -- (0, 0.56);
      \draw[ax] (0, 0) -- (-0.06, 0);
      \begin{scope}[shift={(\tz, 0)}, x=\px cm, y=\vs cm]
        \draw[tr] plot coordinates {\bsVsoft};
      \end{scope}
      \node[note, anchor=east] at (\tw, {-2.2*\vs}) {continuous};
      \node[note, anchor=north east] at ({\tz - 0.03}, {\vs*\bsVin - 0.02}) {$\pgfmathprintnumber[fixed, precision=3]{\bsVin}$\,m/s};
      \node[note, anchor=south east] at (\tw, {\vs*\bsVout + 0.02}) {$\pgfmathprintnumber[fixed, precision=3]{\bsVout}$\,m/s};
      \node[note] at ({\tz + 0.5*\px*\bsTau}, {1.06 - \yv}) {contact};
    \end{scope}
    \pgfmathsetmacro\fs{0.8/\bsPeak}
    \draw[ax, ->] (0, 0) -- (0, 0.95);
    \draw[ax] (0, 0) -- (\tw, 0);
    \draw[ax] (0, 0) -- (-0.06, 0);
    \foreach \t in {-10, 0, 10, 20, 30} {
      \draw[ax] ({\tz + \px*\t}, 0) -- ({\tz + \px*\t}, -0.06);
      \node[anchor=north] at ({\tz + \px*\t}, -0.06) {$\t$};
    }
    \begin{scope}[shift={(\tz, 0)}, x=\px cm, y=\fs cm]
      \draw[tr] (0, 0) -- plot coordinates {\bsForce};
    \end{scope}
    \draw[guide] ({\tz + \px*\bsPeakT}, 0.8) -- ({\tz + \px*\bsTau + 0.1}, 0.8);
    \node[note, anchor=west] at ({\tz + \px*\bsTau + 0.1}, 0.8) {\bsPeakN\,N};
    \node[note, anchor=south east, align=right] at ({\tz - 0.03}, 0) {jumps\\[-1.5pt]\bsJumpN\,N};
    \node[anchor=north] at ({0.5*\tw}, -0.34) {time after touchdown [ms]};
    \node[anchor=east] at (-0.08, \yv) {$0$};
    \node[anchor=east] at (-0.08, 0) {$0$};
    \node[rotate=90] at (-0.5, \yv) {velocity};
    \node[rotate=90] at (-0.5, 0.45) {force};
  \end{scope}
\end{tikzpicture}}
  \caption{\textbf{The ball between two walls.} (a) From a start $x_0$ the ball bounces for $1$\,s under $100$ pushes. Perturbing one push, $u_i$ at step $i$, by $\delta u_i$ (teal) affects
  every later bounce and changes the final state by $\delta x(T)$. The Jacobian $\mathcal{J}$ contains this response for each push. (b) Experiment~\ref{exp:ball-contact}, the first
  bounce at $4$\,m/s. The ball penetrates the wall for $16.7$\,ms, the velocity is continuous, and the force jumps at touchdown.}
  \label{fig:ball_setup}
\end{figure}

\subsection{A Ball Between Two Walls}
\label{sec:ball}

\paragraph{Setup}
A ball of mass $m = 1$\,kg moves along a line between two walls for $1$\,s, without gravity or friction, and its bounces are inelastic.
It is pushed by a force held constant over each $10$\,ms control step
(Fig.~\ref{fig:ball_setup}(a)). The simulation runs in MuJoCo MJX
at steps of $100$\,$\mu$s, from $400$ random starts between the walls at $0.1$ to $12$\,m/s.

\experiment{soft contact}\label{exp:ball-contact}
Even a soft contact is a hybrid event. In Fig.~\ref{fig:ball_setup}(b) the velocity is continuous at touchdown but the contact force jumps,
which requires the saltation matrix. The ball hits the wall at $4$\,m/s and leaves it at $3.435$\,m/s, a restitution of $e = 0.859$.

\experiment{Jacobian accuracy}\label{exp:ball-jacobian}
For each start we compute $\mathcal{J} = \der{u(\cdot)}{\phi}$, the $2 \times 100$ Jacobian of the final position and
velocity with respect to the $100$ pushes, linearized about zero force, under each rule.

\subparagraph{Ground truth}
The reference is a rigid ball with the same
restitution $e$, which does not penetrate the wall but bounces at once, $v^+ = -e\, v^-$. Over a time $t$ between bounces its state $x = (p, v)$, position and velocity, maps by
$\Phi(t)$, and a force $u$ held over that time adds $B(t)\, u$,
\begin{equation}
  \label{eq:ball-maps}
  \Phi(t) = \begin{bmatrix} 1 & t \\ 0 & 1 \end{bmatrix}, \qquad B(t) = \frac{1}{m} \begin{bmatrix} t^2 / 2 \\ t \end{bmatrix}.
\end{equation}
At either wall its reset Jacobian and its saltation matrix~\eqref{eq:saltation_bg} are, at zero force,
\begin{equation}
\label{eq:ball-xi}
    \der{x}{R^-} = \begin{bmatrix} 1 & 0 \\ 0 & -e \end{bmatrix}, \qquad \Xi = \begin{bmatrix} -e & 0 \\ 0 & -e \end{bmatrix},
\end{equation}
computed as in the worked examples of~\cite{kong2024saltation}.
We construct the exact Jacobian $\mathcal{J}_{\mathrm{exact}}$ of the rigid ball by hand from $\Phi$, $B$ and $\Xi$. Each of its columns
is one push's $B$ carried through every later flight $\Phi$ and bounce $\Xi$ (Lemma~\ref{lem:k-transitions}).

\begin{figure}[t]
  \centering
  \includegraphics[width=\columnwidth]{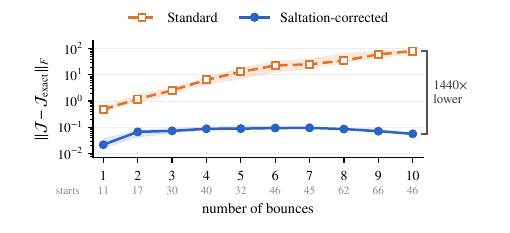}
  \caption{\textbf{Experiment~\ref{exp:ball-jacobian} (Jacobian accuracy).} The error of each rule's Jacobian against the exact one, by the number of bounces within the horizon, as medians
  over the starts (how many, in gray) and the middle half (bands). The bracket gives how many times lower the saltation-corrected error is at ten
  bounces.}
  \label{fig:ball_norm}
\end{figure}

\subparagraph{Result}
Fig.~\ref{fig:ball_norm} shows the error $\|\mathcal{J} - \mathcal{J}_{\mathrm{exact}}\|_F$ of each rule, in the
Frobenius norm (rows in m/N and m\,s$^{-1}$/N), by the number of bounces within the horizon. With no bounce the two rules coincide (not shown).
The \std\ error compounds and grows with every bounce, from $0.48$ at one to $81$ at ten. The \sal\
error stays between $0.022$ and $0.095$, and is $1440$ times lower at ten bounces.

\begin{figure}[t]
  \centering
  \begin{tikzpicture}[x=1.45cm, y=1.45cm, >=Stealth, line cap=round,
    every node/.style={font=\footnotesize, text=ink, inner sep=0pt},
    tag/.style={fill=white, rounded corners=2.4pt, inner xsep=3.2pt, inner ysep=1.5pt, anchor=west},
  ]
  \definecolor{liqA}{HTML}{3D70C9}
  \definecolor{liqB}{HTML}{90AEE2}
  \definecolor{air}{HTML}{EAF0FA}
  \definecolor{ink}{HTML}{2A2A2A}
  \definecolor{slate}{HTML}{56626C}
  \def\L{-1.2} \def\R{4.15} \def\H{1.18} \def\X{1.36}
  \fill[liqA] (\L, -\H) rectangle (\R, -1/3);
  \fill[liqB] (\L, -1/3) rectangle (\R, 1/3);
  \fill[air] (\L, 1/3) rectangle (\R, \H);
  \draw[white, line width=1.1pt, line cap=butt] (\L, -1/3) -- (\R, -1/3) (\L, 1/3) -- (\R, 1/3);
  \draw[gray!60, line width=0.4pt] (\L, -\H) rectangle (\R, \H);
  \draw[ink!50, line width=0.45pt, dash pattern=on 1.2pt off 1.5pt] (0, 0) circle (1);
  \draw[ink!60, line width=0.45pt] (0, 0) -- (0, 1.1);
  \node[anchor=west, text=ink!80] at (0.05, 1.07) {$\theta = 0$};
  \coordinate (bob) at ({sin(125)}, {cos(125)});
  \draw[->, ink!85, line width=0.55pt] (90:0.36) arc (90:-35:0.36);
  \node[font=\small] at (27:0.52) {$\theta$};
  \draw[ink, line width=1.1pt] (0, 0) -- (bob);
  \shade[ball color=slate] (bob) circle (0.085);
  \draw[->, ink!85, line width=0.55pt] (245:0.2) arc (245:115:0.2);
  \node[font=\small, anchor=east] at (180:0.25) {$u$};
  \fill[white] (0, 0) circle (0.04);
  \draw[ink, line width=0.6pt] (0, 0) circle (0.04);
  \node[anchor=west] at (\X, 0.76) {\textbf{C}\quad air};
  \node[anchor=west] at (\X, 0) {\textbf{B}\quad liquid, 0.17 Pa\,s};
  \node[anchor=west, text=white] at (\X, -0.76) {\textbf{A}\quad liquid, 0.33 Pa\,s};
  \node[tag] at (\X - 0.08, 1/3) {speed $\times$0.95, either way};
  \node[tag] at (\X - 0.08, -1/3) {speed $\times$0.7 rising, $\div$0.7 sinking};
\end{tikzpicture}
  \caption{\textbf{The strata pendulum.} The bob swings through two liquids, A and B, and the air C. Crossing an interface rescales
  its speed as marked. $\theta$ is measured from the upright and $u$ is the pivot torque.}
  \label{fig:strata_model}
\end{figure}
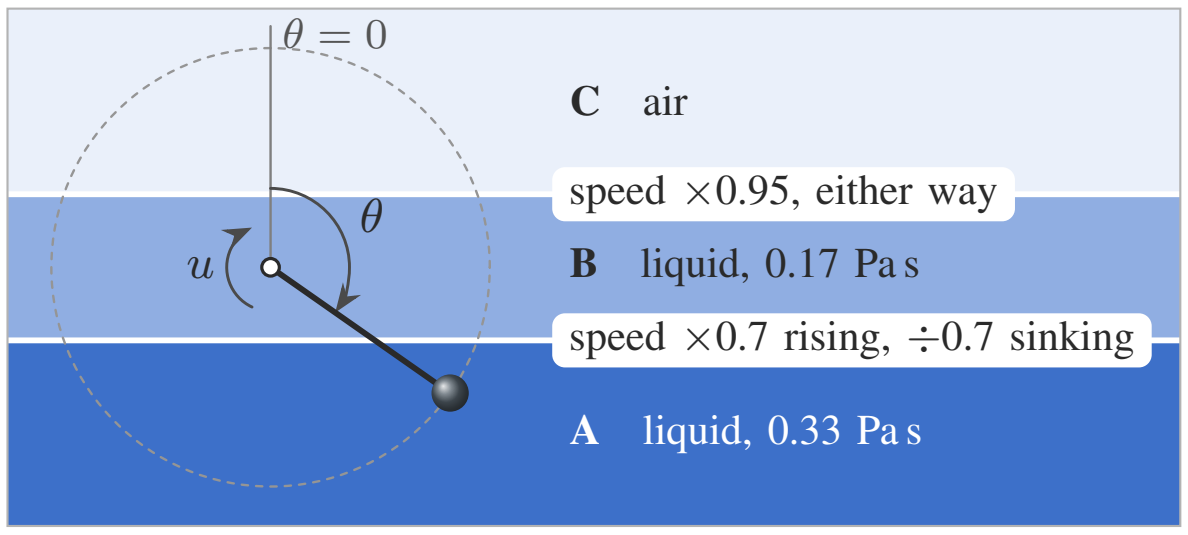

\subsection{A Pendulum Through Fluid Strata}
\label{sec:strata}

\begin{figure}[t]
  \centering
  \includegraphics[width=\columnwidth]{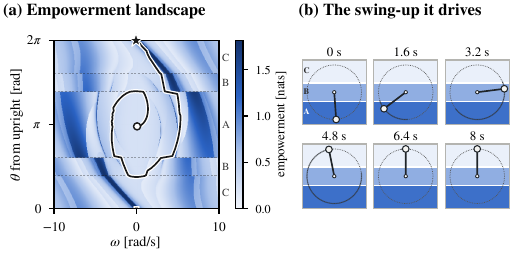}
  \caption{\textbf{Experiment~\ref{exp:strata-swing} (swing-up).} (a) Saltation-corrected empowerment over the state ($T = 1$\,s, $P = 100$), each band lettered by the bob's layer,
  with the interfaces dashed. In black, the swing-up its gradient drives from near rest (open dot) to upright at $8$\,s (star).
  (b) That swing-up every $1.6$\,s.}
  \label{fig:strata_swing}
\end{figure}

\paragraph{Setup}
A pendulum (mass $1$\,kg, length $1$\,m, $\theta = 0$ upright, $\omega$ its angular velocity) is driven by a pivot torque of at most $3$\,N\,m, and its bob
swings through two liquids of one density, in which buoyancy halves gravity, each $2/3$\,m deep and the upper one half as viscous as the lower, with air above
(Fig.~\ref{fig:strata_model}). The mode is the layer the bob is in, lettered A and B for the liquids from the bottom and C for the air.
Both interfaces are events. The liquid's surface is a lossy
membrane, $\omega \mapsto 0.95\, \omega$ either way, and the interface between the liquids scales the speed, $\omega \mapsto 0.7\, \omega$ rising and
$\omega / 0.7$ sinking. The pendulum runs in the hybrid-automaton simulator with a control step of $20$\,ms, and its empowerment is over a horizon
$T = 1$\,s ($50$ steps) with power $P = 100$. The free motion crosses up to $7$ interfaces within the horizon.
Here we follow the correction from the event times to the empowerment, and to an agent that climbs the empowerment. The event times are measured
on a recorded swing-up, whose controller comes last (Fig.~\ref{fig:strata_swing}).

\begin{figure}[t]
  \centering
  \includegraphics[width=\columnwidth]{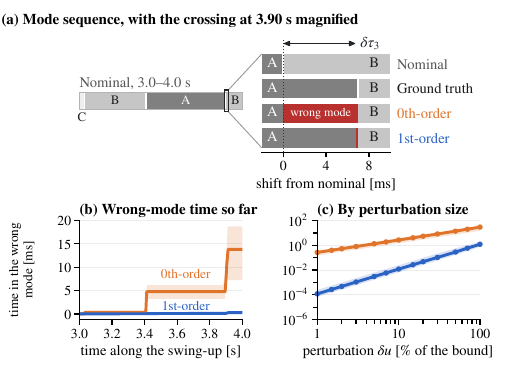}
  \caption{\textbf{Experiment~\ref{exp:strata-modes} (mode mismatch).} One horizon of the swing-up of Fig.~\ref{fig:strata_swing}, the $1$\,s from $3$\,s. (a) The
  strip shows the modes of the nominal rollout, lettered by layer as in Fig.~\ref{fig:strata_model}, and the bars magnify its crossing
  at $3.90$\,s, with time measured from the nominal crossing. The last two bars are the modes each rule's derivative predicts for it, the \std\
  rule's 0th-order correction and the \sal\ rule's 1st-order correction. The perturbation is a random Gaussian torque, a new value
  every control step, with a standard deviation of 50\% of the action bound. Of those drawn, the bars show the one with the median gap
  between the rules. The dotted line marks the nominal crossing, the arrow its shift $\delta\tau_3$ of~\eqref{eq:mismatch-shift}, and red
  marks where a predicted mode is wrong, at true scale. (b) The
  time each rule's schedule has spent in the wrong mode so far, over every perturbation, with the median as a line and the middle
  half as a band (lower is better). (c) That time by the horizon's end against the standard deviation of the perturbation $\delta u$.}
  \label{fig:strata_modes}
\end{figure}

\experiment{mode mismatch}\label{exp:strata-modes}
A trajectory does not depend on the rule, but the schedule of modes its derivative assumes does. The \std\ rule leaves
every crossing at its nominal time $\tau_k$, a zeroth-order correction, and the \sal\ rule moves it to $\tau_k + \delta\tau_k$, a
first-order correction. The shift is Eq.~\eqref{eq:shift} at crossing $k$, built from the guard gradient and the crossing rate that
also enter $\Xi_k$:
\begin{equation}
  \label{eq:mismatch-shift}
  \delta\tau_k \;=\; -\,\frac{\der{x}{g_k^-}\,\delta x_k^-}{\der{x}{g_k^-}\,f_k^-}, \qquad \delta x_k^- \;=\; \der{u(\cdot)}{x_k^-}\,\delta u,
\end{equation}
with $\delta u$ the perturbation of the actions, $f_k^-$ the vector field just before the crossing, and $\der{u(\cdot)}{x_k^-}$ the
saltation-corrected sensitivity of the state there (Lemma~\ref{lem:k-transitions} over the earlier crossings). The strata's guards
$g_k$ do not depend on time. We roll out one horizon of the swing-up of
Fig.~\ref{fig:strata_swing}, the $1$\,s from its own state at $3$\,s, the second of its first eight with the most crossings.
The bob falls from the air through both liquids and climbs back into the upper one. We roll it out under its own actions and
under random perturbations of them (a
Gaussian torque, a new value every control step), and compare each rule's schedule with the
simulator's (Fig.~\ref{fig:strata_modes}).

\subparagraph{Result}
At a standard deviation of half the action bound, $1.5$\,N\,m, near the root mean square of $1.4$\,N\,m per step that the
empowerment budget $P = 100$ allows, the $3$ crossings move by a median of $3.4$\,ms, all of which the \std\ schedule misses, while the \sal\ schedule misses by a median of $0.05$\,ms.
Over the horizon the \std\ schedule spends $13.8$\,ms in the wrong mode against $0.28$\,ms, and the \sal\ schedule is the closer
one under every perturbation. Its error grows with the square of the perturbation and the \std\ error in proportion to it (Fig.~\ref{fig:strata_modes}(c)),
so the gap narrows as the perturbations grow, from a factor of about $7300$ at $0.3\%$ of the bound to $49$ at $50\%$ and
$24$ at $100\%$. No perturbed rollout gains or loses a crossing at any of these sizes.

\experiment{empowerment accuracy}\label{exp:strata-capacity}
Both rules estimate the capacity $C$ of the nonlinear channel from $u$ to $\phi + \sigma\xi$ (the output $y$ of~\eqref{eq:channel}).

\subparagraph{Ground truth}
We compute this capacity with no derivative involved, by Blahut--Arimoto~\cite{blahut1972computation, arimoto1972algorithm} over a finite set of action sequences,
as~\cite{jung2011empowerment} do for continuous states, here under the power constraint. The actions are held over two equal blocks, so
that the set can cover them, and both rules' estimates are computed for this same channel. The set is $512$
commands drawn from $\mathcal{N}(0, P\, \mathbf{I})$ and rolled out through the simulator. The $0.9\%$ of states at which their
outputs lie more than a hundred noise widths apart are beyond the computation's numerical range and are excluded.
A sweep of the noise $\sigma$ at fixed $P / \sigma^2$ $= 100$ leaves both rules'
$\E$ unchanged while the informative inputs shrink into the range where the map is linear, and the capacity tends to the
linear capacity of the map's \emph{true} derivative, so whichever rule it converges onto has the right Jacobian.

\begin{figure}[t]
  \centering
  \includegraphics[width=\columnwidth]{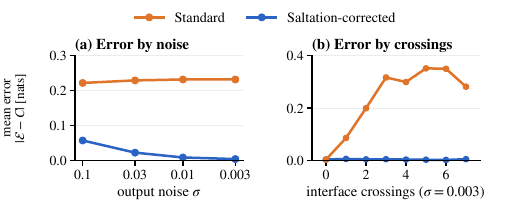}
  \caption{\textbf{Experiment~\ref{exp:strata-capacity} (empowerment accuracy).} (a) The mean error of each estimate against the capacity over the $129{,}183$ states in range at
  every noise, as the noise shrinks. (b) The error at $\sigma = 0.003$ binned by the number of interface
  crossings of the free motion within the horizon. The saltation-corrected estimate stays at the estimator's floor, while the
  standard one grows with the crossings.}
  \label{fig:strata_errors}
\end{figure}

\subparagraph{Result}
Over a $361 \times 361$ grid of states (Fig.~\ref{fig:strata_errors}), as the noise falls from $1$ to $0.003$ the mean
error of the saltation estimate falls from $0.20$ to $0.004$\,nats, while the standard estimate's rises from $0.12$ to $0.23$\,nats, and
 the share of states at which the saltation estimate is the closer one rises from $36\%$ to $89\%$. Binned by the
number of interface crossings at $\sigma = 0.003$, the saltation error is at most $0.007$\,nats in every bin from $0$ to $7$
crossings, while the standard error grows from $0$ at no crossing to $0.35$\,nats at $5$ to $6$ crossings. This is the compounding
of Lemma~\ref{lem:k-transitions}, measured. At unit noise the standard estimate is nominally closer at most states, an error that
happens to offset the linear model's own, which is why the ground truth has to be approached through the noise.

\experiment{swing-up}\label{exp:strata-swing}
Fig.~\ref{fig:strata_swing}(a) shows the saltation-corrected estimate over the state. It is low at the hanging rest and grows with
the swing, and it has sharp edges along the states whose free motion reaches an interface just at the horizon's end. Climbing
it pumps the pendulum up. A controller that follows the estimate's native gradient, autodiff of $\E$ through the rollout, and applies the full torque in the
direction that raises the estimate after one held step (the gradient pulled back through that step) swings the bob from near rest through both liquids and holds it upright from
$4.8$\,s (Fig.~\ref{fig:strata_swing}(b)). The motor is too weak for a straight lift, so swinging is the only way up.

\subsection{Bipedal Walker on a Hill with Payload}
\label{sec:exp:bipedal_walker}

\begin{figure}[t]
  \centering
  \begin{tikzpicture}[x=1.75cm, y=1.75cm, >={Stealth[length=3.6pt, width=2.9pt]}, line cap=round, line join=round,
    every node/.style={font=\footnotesize, text=ink, inner sep=1pt},
    lbl/.style={font=\scriptsize, text=ink!80},
    lead/.style={ink!45, line width=0.3pt},
    torque/.style={->, ctrl, line width=0.75pt},
    ref/.style={ink!55, line width=0.35pt, dash pattern=on 1.5pt off 1.3pt},
  ]
  \definecolor{ink}{HTML}{22262B}
  \definecolor{slate}{HTML}{56626C}
  \definecolor{ctrl}{HTML}{00829B}
  \definecolor{wood}{HTML}{C4A273}
  \definecolor{ground}{HTML}{DEDCD4}
  \def\aOne{-49} \def\bOne{20} \def\aTwo{12} \def\bTwo{16} \def\sl{8}
  \coordinate (hip) at (0, 0);
  \coordinate (knee1) at ({-0.5*sin(\aOne)}, {-0.5*cos(\aOne)});
  \coordinate (foot1) at ($(knee1) + ({-0.5*sin(\bOne)}, {-0.5*cos(\bOne)})$);
  \coordinate (knee2) at ({-0.5*sin(\aTwo)}, {-0.5*cos(\aTwo)});
  \coordinate (foot2) at ($(knee2) + ({-0.5*sin(\bTwo)}, {-0.5*cos(\bTwo)})$);
  \coordinate (contact) at ($(foot2) + ({0.03*sin(\sl)}, {-0.03*cos(\sl)})$);
  \coordinate (gl) at ($(contact) + (-1.60, {-1.60*tan(\sl)})$);
  \coordinate (gr) at ($(contact) + (1.24, {1.24*tan(\sl)})$);
  \foreach \k in {0,...,23} {
    \pgfmathsetmacro{\p}{100*(1 - \k/24)^1.3}
    \fill[ground!\p!white] ($(gl) + (0, -0.0042*\k)$) -- ($(gr) + (0, -0.0042*\k)$) -- ++(0, -0.0056) -- ($(gl) + (0, -0.0042*\k - 0.0056)$) -- cycle;
  }
  \newcommand{\capsule}[4]{%
    \draw[ink!80, line width=#3 + 0.6pt] (#1) -- (#2);
    \foreach \i in {0,...,18} {
      \pgfmathsetmacro{\w}{1 - \i/19}
      \pgfmathsetmacro{\m}{100 - 3.4*\i}
      \pgfmathsetmacro{\sh}{0.17*\i/19}
      \draw[#4!\m!white, line width=\w*#3, shift={(-\sh*#3*0.6, \sh*#3*0.35)}] (#1) -- (#2);
    }}
  \newcommand{\softshadow}[2]{%
    \foreach \k in {1,...,10} \fill[ink, opacity=0.028, rotate around={\sl:(#1)}] (#1) ellipse ({#2*\k/10} and {0.022*\k/10});}
  \coordinate (under1) at ($(contact) + ({0.45}, {0.45*tan(\sl)})$);
  \coordinate (boxbase) at ($(contact) + (-1.34, {-1.34*tan(\sl)})$);
  \softshadow{contact}{0.13}
  \softshadow{under1}{0.10}
  \softshadow{boxbase}{0.31}
  \draw[ink!60, line width=0.5pt] (gl) -- (gr);
  \coordinate (boxc) at ($(boxbase) + ({-0.2*sin(\sl)}, {0.2*cos(\sl)})$);
  \begin{scope}[shift={(boxc)}, rotate=\sl]
    \draw[wood!45!ink, fill=wood!62!white, line width=0.4pt] (-0.2, 0.2) -- (-0.145, 0.243) -- (0.255, 0.243) -- (0.2, 0.2) -- cycle;
    \draw[wood!45!ink, fill=wood!72!black, line width=0.4pt] (0.2, 0.2) -- (0.255, 0.243) -- (0.255, -0.157) -- (0.2, -0.2) -- cycle;
    \shade[draw=wood!45!ink, line width=0.4pt, left color=wood!86!white, right color=wood!97!black, shading angle=135] (-0.2, -0.2) rectangle (0.2, 0.2);
  \end{scope}
  \draw[ink!85, line width=0.65pt] (hip) .. controls ($(hip)!0.5!(boxc) + (0.02, -0.40)$) and ($(hip)!0.5!(boxc) + (0.02, -0.40)$) .. (boxc);
  \fill[ink!85] (boxc) circle (0.016);
  \capsule{hip}{knee2}{4.0pt}{slate!42!white}
  \capsule{knee2}{foot2}{3.0pt}{slate!42!white}
  \capsule{hip}{knee1}{4.0pt}{slate}
  \capsule{knee1}{foot1}{3.0pt}{slate}
  \foreach \i in {0,...,22} {
    \pgfmathsetmacro{\r}{0.1*(1 - \i/23)}
    \pgfmathsetmacro{\m}{100 - 3.0*\i}
    \fill[slate!88!black!\m!white, shift={(-0.0011*\i, 0.0013*\i)}] (0, 0) circle (\r);
  }
  \draw[ink!85, line width=0.4pt] (hip) circle (0.1);
  \foreach \p in {knee1, knee2} {
    \fill[white] (\p) circle (0.021);
    \draw[ink!85, line width=0.45pt] (\p) circle (0.021);
  }
  \draw[ref] (0, 0.125) -- (0, 0.30);
  \draw[ref] ({0.125*sin(26)}, {0.125*cos(26)}) -- ({0.30*sin(26)}, {0.30*cos(26)});
  \draw[-{Stealth[length=2.8pt, width=2.5pt]}, ink, line width=0.5pt] (0, 0.255) arc (90:64.5:0.255);
  \node[anchor=south] at (0.07, 0.285) {$\theta_y$};
  \draw[torque] (32:0.205) arc (32:-33:0.205);
  \node[text=ctrl, anchor=west] at (5:0.235) {$u_{h_1}$};
  \draw[torque] (174:0.205) arc (174:110:0.205);
  \node[text=ctrl, anchor=south east] at (141:0.22) {$u_{h_2}$};
  \draw[torque] ($(knee1) + (72:0.135)$) arc (72:-72:0.135);
  \node[text=ctrl, anchor=west] at ($(knee1) + (0.155, -0.01)$) {$u_{k_1}$};
  \draw[torque] ($(knee2) + (236:0.14)$) arc (236:100:0.14);
  \node[text=ctrl, anchor=north east] at ($(knee2) + (-0.12, -0.10)$) {$u_{k_2}$};
  \coordinate (sole) at ($(foot1) + ({0.03*sin(\sl)}, {-0.03*cos(\sl)})$);
  \path let \p1 = (sole), \p2 = (contact) in coordinate (below) at (\x1, {\y2 + (\x1 - \x2)*tan(\sl)});
  \draw[ink!55, line width=0.3pt] ($(sole) + (0.02, 0)$) -- ($(sole) + (-0.125, 0)$);
  \draw[{Stealth[length=1.9pt, width=1.8pt]}-{Stealth[length=1.9pt, width=1.8pt]}, ink, line width=0.4pt] ($(sole) + (-0.09, 0)$) -- ($(below) + (-0.09, {-0.09*tan(\sl)})$);
  \node[anchor=east] at ($(sole)!0.5!(below) + (-0.115, 0.0)$) {$g$};
  \draw[lead] (0.085, 0.065) -- (0.31, 0.225);
  \node[lbl, anchor=west] at (0.32, 0.245) {hip, 10 kg};
  \draw[lead] ($(hip)!0.5!(knee1) + (0.03, 0.03)$) -- (0.58, -0.135);
  \node[lbl, anchor=west] at (0.595, -0.135) {thigh, 0.5 m};
  \draw[lead] ($(knee1)!0.5!(foot1) + (0.03, 0)$) -- (0.58, -0.58);
  \node[lbl, anchor=west] at (0.595, -0.58) {shin, 0.5 m};
  \node[lbl, anchor=south] at ($(hip)!0.45!(boxc) + (-0.13, -0.12)$) {rope, 2 m};
  \node[lbl, anchor=south] at ($(boxc) + (0.02, 0.27)$) {box, 1 kg};
  \draw[lead] (-0.105, -0.01) -- (-0.33, -0.045);
  \node[anchor=east] at (-0.335, -0.045) {$(x, z_{\mathrm{hip}})$};
  \draw[->, ink, line width=0.5pt] (-1.72, 0.0) -- ++(0.27, 0) node[anchor=west] {$x$};
  \draw[->, ink, line width=0.5pt] (-1.72, 0.0) -- ++(0, 0.27) node[anchor=south] {$z$};
\end{tikzpicture}
  \caption{\textbf{The bipedal walker.} It has a hip mass supported by two articulated legs, each consisting of a thigh and a shin
  connected at a knee. Its state coordinates are the hip's horizontal position $x$, its height $z_{\mathrm{hip}}$ ($z$ points up), the body pitch
  $\theta_y$, and four joint angles ($7$ DoF). Four motor torques actuate the joints, two at the hips ($u_{h_1}, u_{h_2}$) and two at the
  knees ($u_{k_1}, u_{k_2}$).}
  \label{fig:walker}
\end{figure}
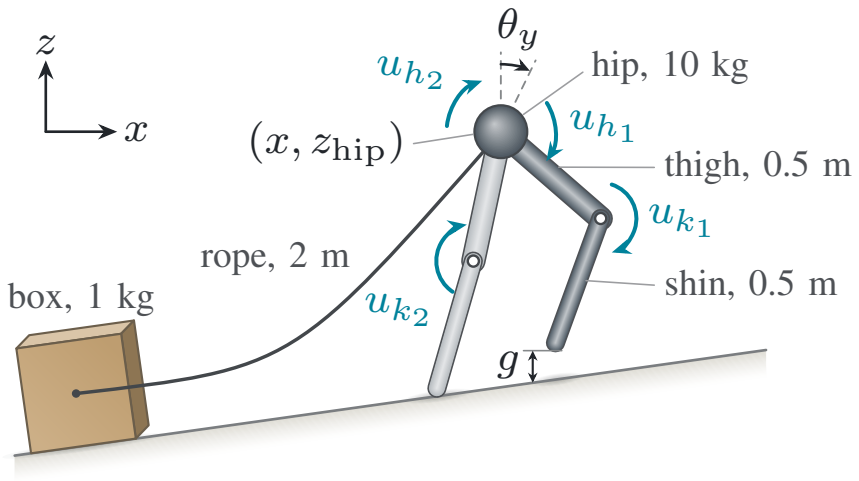

\begin{figure}[t]
  \centering
  \includegraphics[width=\columnwidth]{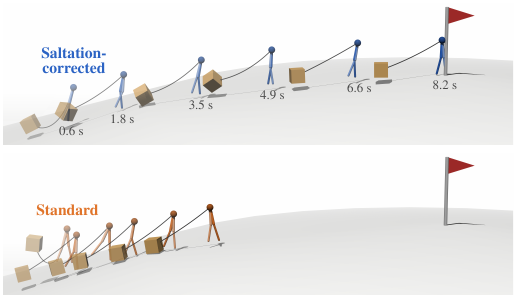}
  \caption{\textbf{Experiment~\ref{exp:walker} (hill climb).} Simulation snapshots of the bipedal walker on hill terrain with the tethered payload. Seed 5
  runs under each rule from the same start. The flag marks the summit.}
  \label{fig:biped_hill}
\end{figure}

\paragraph{Setup}
The bipedal walker is a planar walking robot consisting of a hip mass with two articulated legs, thigh and shin segments
connected at the knee, shown in Fig.~\ref{fig:walker}. This system represents a higher-dimensional hybrid model than the ball or pendulum,
with contact-driven transitions at foot strike and lift-off, dozens of them in every horizon. In our scenario
the walker traverses a sloped surface with a box tethered to its hip mass. The hill's top lies $11$\,m ahead and $1.37$\,m above the
start, and the $1$\,kg box is on a $2$\,m rope. The hip is a $10$\,kg sphere (on top of the legs in Fig.~\ref{fig:biped_hill}), each leg a thigh and a shin of $0.5$\,m, and the hip and knee motors
reach $300$ and $200$\,N\,m at the command bound $u_{\max} = 10$. The walker is dropped onto the lower slope, has a state dimension of $27$ with the box included.

\paragraph{Controller}
The agent acts to \emph{maximize empowerment}, with no external reward. Following the gradient of the empowerment, as done on the pendulum, is
too expensive here, so the agent maximizes greedily at each control step. Each of the four motor commands is constrained to
the two values $\pm u_{\max}$, giving $2^4 = 16$ candidate actions. The agent simulates a one-step rollout from each candidate
and selects the one whose resulting state has the highest empowerment. The walker runs in MuJoCo MJX with a control step
of $\Delta t = 2.5$\,ms (one simulation step), and its empowerment is taken over a horizon $T = 0.75$\,s ($300$ steps) with a power budget
$P = 10$ for the empowerment channel, whereas $u_{\max}$ is the largest motor command. We run this agent under each rule, and the two agents differ in nothing else.

\experiment{hill climb}\label{exp:walker}
Each agent is evaluated over ten independent runs of at most $10$\,s, from ten
initial conditions shared by the two.

\subparagraph{Evaluation metric}
Success means ascending the hill while remaining upright, and an agent has fallen over once its hip touches the ground.

\subparagraph{Result}
On the hill with payload (Fig.~\ref{fig:biped_hill}, Table~\ref{tab:walker}), the saltation-corrected agent ascends to the summit in all ten runs,
and the standard agent in none. The saltation-corrected agent reaches the summit after $7.2$ to $8.5$\,s and never falls before its run ends at $10$\,s.
In seven runs the standard agent falls over at the foot of the hill after $1.0$ to $1.9$\,s. In the other three it climbs part of the way, and in only one does it remain upright for the full duration.

\begin{table}[t]
  \caption{Experiment~\ref{exp:walker} (hill climb) in ten runs per rule}
  \label{tab:walker}
  \centering
  \footnotesize
  \renewcommand{\arraystretch}{1.25}
  \begin{tabular*}{\columnwidth}{@{\extracolsep{\fill}}lcc@{}}
  \toprule
   & \textcolor{salblue}{\textbf{Saltation-corrected}} & \textcolor{stdorange}{\textbf{Standard}} \\
  \midrule
  Upright for the full $10$\,s & $\mathbf{10}$ \textbf{of} $\mathbf{10}$ & $1$ of $10$ \\
  Reached the summit & $\mathbf{10}$ \textbf{of} $\mathbf{10}$ & $0$ of $10$ \\
  Time to the summit [s] & $7.2$ to $8.5$ & -- \\
  \bottomrule
  \end{tabular*}\\[3pt]
  \parbox{\columnwidth}{\scriptsize Ranges over the ten runs, started alike for both agents.}
\end{table}

\section{Discussion and Limitations}
\label{sec:discussion}

\paragraph{Summary}
We presented a closed-form first-order sensitivity for hybrid dynamics across an arbitrary number of contact events
(Lemma~\ref{lem:k-transitions}), extending the saltation matrix from a single-impact correction to a globally consistent action-to-state
Jacobian. It directly replaces the naive Jacobian wherever first-order analysis crosses a hybrid event, regardless of the downstream
consumer.
On a ball between two walls, under MuJoCo's soft contact, it is $1440$ times closer to the exact Jacobian
than the standard rule at ten bounces. On the pendulum the standard estimate's error grows with the number of crossings, to $0.35$\,nats
at $5$ to $6$, while the saltation-corrected one stays within $0.007$\,nats. On the walker the saltation-corrected estimate surfaces a behavior, hill ascent
with a tethered payload, that the standard one cannot recover, with no extrinsic reward.

\paragraph{Limitations}
The saltation formula assumes a smooth guard surface and a single active contact mode at the moment of a transition. Simultaneous or corner
contacts require a generalized operator that can handle more complex interaction of multiple
guards~\cite{burden2016event}. The saltation matrix is singular at a grazing crossing, and the exact sensitivity there is genuinely large. The derivative also
inherits any errors of the model, since an error in a guard or a reset enters its
saltation matrix and every later factor. On the whole, the construction assumes an analytic model with differentiable dynamics, and extending it to
black-box or learned simulators requires approximating the saltation term itself. All results here are in simulation, and hardware validation,
where contact timing is noisy and model mismatch is unavoidable, remains crucial future work. Finally, our experiments \emph{are not meant
to compete with RL-based solutions to the given tasks}. Empowerment assumes no external reward and focuses on producing plausible default behaviors
from the dynamics of the agent alone.

\paragraph{Future work}
Extending the saltation treatment to simultaneous contact configurations, and replacing the differentiable simulator with a learned world
model, would be needed for dexterous manipulation or other systems where analytic dynamics are unavailable. Integrating empowerment as a dense
auxiliary objective alongside an extrinsic task reward offers a concrete route to using the saltation-corrected gradients inside standard
reinforcement-learning pipelines. Beyond empowerment, the saltation-corrected Jacobian applies to any consumer of trajectory Jacobians on
contact-rich dynamics (trajectory optimization, Kalman filtering, reachability analysis, gradient-based MPC).

\bibliographystyle{IEEEtran}
\bibliography{references}

\end{document}